\pdfoutput=1

\documentclass[pdflatex,sn-nature]{sn-jnl}% Style for submissions to Nature Portfolio journals
\usepackage{graphicx}%
\usepackage{multirow}%
\usepackage{amsmath,amssymb,amsfonts}%
\usepackage{amsthm}%
\usepackage[title]{appendix}%
\usepackage{xcolor}%
\usepackage{textcomp}%
\usepackage{manyfoot}%
\usepackage{booktabs}%
\makeatletter\def\caption@documentclass{standard}\makeatother
\usepackage{algorithm}%
\usepackage{algorithmicx}%
\usepackage{algpseudocode}%
\usepackage{listings}%
\usepackage[skip=0pt]{subcaption}
\usepackage{tikz}
\usetikzlibrary{arrows.meta, positioning, shapes.misc, fit, backgrounds}

\definecolor{ciblue}{RGB}{55,138,221}
\definecolor{ciorange}{RGB}{224,123,0}
\definecolor{cigreen}{RGB}{29,158,117}
\definecolor{cired}{RGB}{226,75,74}
\definecolor{cigray}{RGB}{136,135,128}

\newcommand{\umax}{u^{\max}}
\newcommand{\umin}{u^{\min}}
\newcommand{\ymax}{y^{\max}}
\newcommand{\ymin}{y^{\min}}

\theoremstyle{thmstyleone}%
\newtheorem{proposition}{Proposition}% 
\newtheorem{definition}{Definition}
\newtheorem{corollary}{Corollary}

\theoremstyle{thmstyletwo}%

\theoremstyle{thmstylethree}%

\begin{document}

\title[Importance is not influence]{Importance is not influence: separating what matters from what is favourable in explainable AI}


\author*[1,2]{\fnm{Kary} \sur{Fr\"{a}mling}}\email{kary.framling@umu.se}



\affil*[1]{\orgdiv{Computing Science}, \orgname{Ume\r{a} University}, \orgaddress{\street{MIT huset}, \city{Ume\r{a}}, \postcode{901 87}, \country{Sweden}}}

\affil[2]{\orgdiv{Industrial Engineering and Management}, \orgname{Aalto University}, \orgaddress{\street{Maarintie 8}, \city{Espoo}, \postcode{02150}, \country{Finland}}}

% \affil[3]{\orgdiv{Department}, \orgname{Organization}, \orgaddress{\street{Street}, \city{City}, \postcode{610101}, \state{State}, \country{Country}}}


\abstract{Explainable AI (XAI) methods are increasingly required for ensuring that AI systems are considered trustworthy. Yet the dominant XAI paradigm -- additive feature attribution (AFA) -- conflates two distinct notions: how much a feature \textit{matters} in a given context, and whether its current value is \textit{favourable} or \textit{unfavourable}. SHAP, the leading AFA method, assigns near-zero attributions to critically important features whenever their values are close to the implicit reference against which SHAP measures them. This happens frequently, as shown on credit-scoring and house-price benchmarks. Contextual Importance and Utility (CIU), a framework grounded in Multi-Attribute Utility Theory, keeps importance and utility apart as bounded, interpretable quantities. SHAP values are influence values, from which neither can be recovered. From a single definition, CIU addresses five central explanation questions identified in human-centred XAI research: \textit{why}, \textit{why not}, \textit{what if}, \textit{how to} and \textit{why A rather than B}.}

%%================================%%
%% Sample for structured abstract %%
%%================================%%

% \abstract{The abstract serves both as a general introduction to the topic and as a brief, non-technical summary of the main results and their implications. The abstract must not include subheadings (unless expressly permitted in the journal's Instructions to Authors), equations or citations. As a guide the abstract should not exceed 200 words. Most journals do not set a hard limit however authors are advised to check the author instructions for the journal they are submitting to.




\maketitle

% Nature Machine Intelligence imposed structure is:
% \section*{Abstract}

%\section*{Main}

%Introduction

Artificial Intelligence (AI) systems are increasingly used for consequential decisions, such as who receives a loan or which treatment is recommended. As a consequence, the EU AI Act~\cite{EU_AIAct_2024} gives persons affected by decisions based on high-risk AI systems a right to an explanation. Explainable AI (XAI) has developed numerous methods intended to provide such explanations. Yet it remains unclear what an explanation should contain and how it should be presented~\cite{Liao_HCOMP_2022}.

It has been argued that XAI methods should be able to answer the questions that humans naturally ask. A doctor, loan officer or applicant typically asks \textit{why} a decision was made, \textit{why not} a different one, \textit{what if} a feature changed, \textit{how to} obtain a different outcome and \textit{why A rather than B}, among other questions~\cite{LimDeyAvrahami_CHI_2009,LimDey_UbiComp_2009,Miller_ArtificialIntelligence_2019,LiaoEtAl_CHI_2020,Rohlfing2021,Rohlfing2026}.

\begin{figure}[t]
\centering

\begin{subfigure}[b]{0.32\textwidth}
  \centering
  \includegraphics[width=\linewidth]{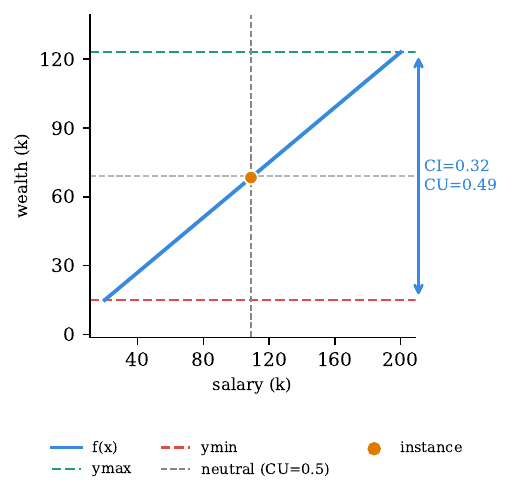}
  \caption{Salary (CI = 0.32, CU = 0.49)}
  \label{fig:io-salary}
\end{subfigure}
\hfill
\begin{subfigure}[b]{0.32\textwidth}
  \centering
  \includegraphics[width=\linewidth]{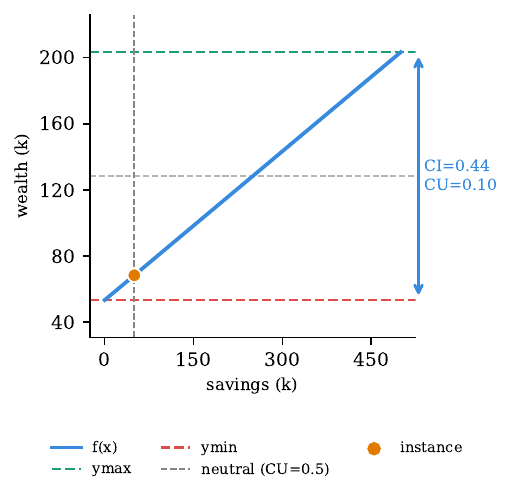}
  \caption{Savings (CI = 0.44, CU = 0.10)}
  \label{fig:io-savings}
\end{subfigure}
\hfill
\begin{subfigure}[b]{0.32\textwidth}
  \centering
  \includegraphics[width=\linewidth]{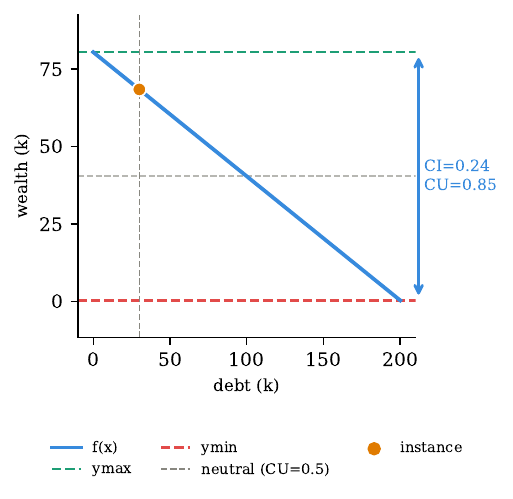}
  \caption{Debt (CI = 0.24, CU = 0.85)}
  \label{fig:io-debt}
\end{subfigure}

\caption{%
  \textbf{IO plots for the wealth model
          (\texttt{wealth = 0.6\,salary + 0.3\,savings $-$ 0.4\,debt}),
          instance with salary at the population mean.}
  Each panel varies one feature across its full range while holding
  the others fixed at the instance values (vertical dashed line, with
  the orange dot marking the current output).
  Green and red dashed lines mark $\ymax_{j,\{i\}}$ and
  $\ymin_{j,\{i\}}$ (the contextual output range for this feature),
  and the right-hand bracket indicates CI.
  The grey dashed line marks the contextual neutral point
  ($\ymin_{j,\{i\}} + \tfrac{1}{2}(\ymax_{j,\{i\}}-\ymin_{j,\{i\}})$),
  where CU\,=\,0.5.
  CU is the normalised position of the orange dot within the bracket.
  Note that CI differs from the raw model coefficient because the
  features have unequal ranges (salary spans 180k, savings 500k,
  debt 200k). CI correctly reflects how much the output
  \emph{could change} by varying each feature in context.
  When all features are normalised to $[0,1]$, CI reduces exactly to
  $|w_i| / (\ymax_{j,\{I\}} - \ymin_{j,\{I\}})$, recovering a
  weight-proportional quantity --- a link to classical utility theory
  in which normalised inputs yield directly comparable importance scores.
  \textbf{Salary:} CI\,=\,0.32 indicates salary is a major driver of
  wealth, yet SHAP assigns it zero attribution because it equals the
  population mean.
  \textbf{Savings:} the largest contextual driver (CI\,=\,0.44), and
  the very low savings (CU\,=\,0.10) strongly limit wealth for this instance.
  \textbf{Debt:} low debt is favourable (CU\,=\,0.85), reflected in
  positive contextual influence despite a negative model coefficient.%
}
\label{fig:io-wealth}
\end{figure}

\begin{figure}[!tbp]
\centering

\begin{subfigure}[b]{0.48\textwidth}
  \centering
  \includegraphics[width=\linewidth]{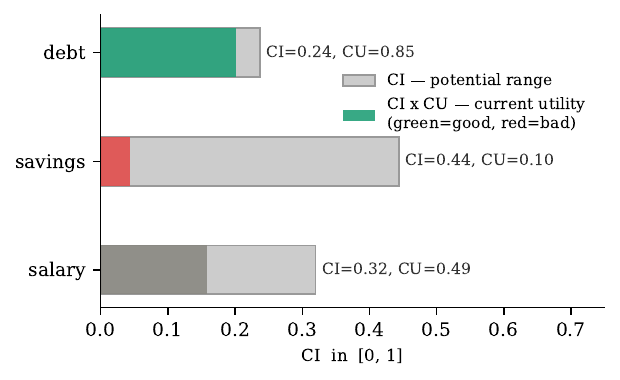}
  \caption{CIU — Potential Influence (PI) plot}
  \label{fig:pi-wealth}
\end{subfigure}
\hfill
\begin{subfigure}[b]{0.48\textwidth}
  \centering
  \includegraphics[width=\linewidth]{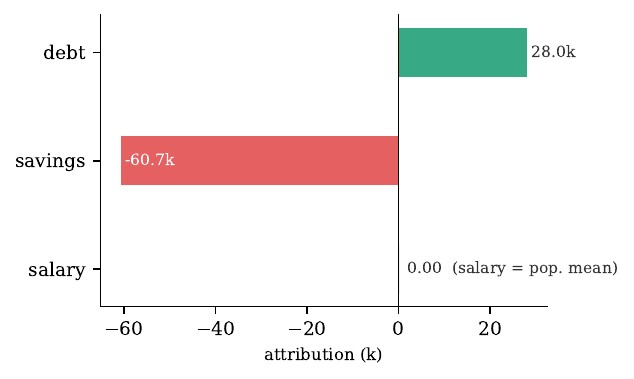}
  \caption{SHAP attributions}
  \label{fig:shap-wealth}
\end{subfigure}\\[6pt]
\begin{subfigure}[b]{0.56\textwidth}
  \centering
  \includegraphics[width=\linewidth]{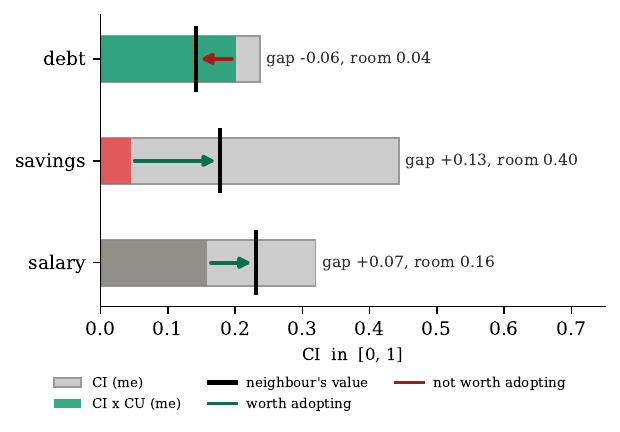}
  \caption{Contrastive PI plot (me vs.\ neighbour)}
  \label{fig:pi-contrastive}
\end{subfigure}

\caption{%
  \textbf{CIU Potential Influence (PI) plots versus SHAP attributions
          for the wealth example.}
  \textbf{a},~The PI plot overlays two bars per feature.
  The transparent bar spans the full CI range, indicating how much
  the output \emph{could} change by modifying that feature.
  The solid bar covers CI\,$\times$\,CU of that range, indicating
  how favourable the current value is.
  Features with a low solid-to-transparent ratio have high potential
  for improvement.
  \textbf{b},~SHAP attributions express deviation of each feature
  from the population-mean baseline.
  Salary receives zero attribution (SHAP\,=\,0.00) because it equals
  the population mean, giving the misleading impression that salary is
  irrelevant to wealth.
  CIU correctly identifies salary as the second most important feature
  (CI\,=\,0.32) with an average current value (CU\,=\,0.49).
  \textbf{c},~Contrastive PI plot answering `How do I get to my
  neighbour's wealth?' (neighbour with salary 150k, savings 200k and debt
  80k, predicted wealth 118k). Bars as in \textbf{a}, in the context of the
  explained person. The black tick marks the CI\,$\times$\,CU that the
  neighbour's value would give, and the arrow the resulting change
  (gap). Each gap equals the contrastive influence $\phi$ of the
  main text with the opposite sign, because it is read from the
  explained person towards the neighbour. Adopting the neighbour's savings and salary helps, adopting the
  neighbour's debt does not, and savings could gain far more (room
  0.40) than the gap to the neighbour (0.13).%
}
\label{fig:pi-vs-shap}
\end{figure}

In practice, even explanations from SHAP~\cite{Lundberg2017}, currently the most widely used XAI method, are easily misunderstood. Consider a model that predicts a person's wealth from salary, savings and debt. For a person whose salary equals the population mean, SHAP assigns salary an attribution of exactly zero, suggesting that salary is irrelevant. Yet salary is one of the most important inputs: had it been different, predicted wealth would have changed substantially (Figs.~\ref{fig:io-wealth} and~\ref{fig:pi-vs-shap}). The attribution is zero not because salary does not matter but because its value coincides with the implicit \textit{reference instance} at which all SHAP attributions vanish. A deviation from the reference instance does not answer any of the questions above. 

%SHAP is the best-founded member of the family of additive feature attribution (AFA) methods, all of which measure features against such a reference. This is not a numerical artefact but a structural consequence of what AFA methods measure: the deviation of the output from its reference value. 

The Contextual Importance and Utility (CIU) method takes a different approach by separating two logically independent concepts. \textit{Importance} is how much the output could change if a feature took a different value, given the current values of all other features. \textit{Utility} is how favourable the feature's current value is for the outcome. A feature can be important with an average value (salary at the mean), important with an unfavourable value (high debt), or unimportant whatever its value. SHAP collapses the two into a single signed number, from which neither can be recovered. 

Building on earlier work on CIU~\cite{Framling_CIU_Theory_AI2022,Framling_xAI_conf_2023}, we make three contributions. First, we make explicit the reference instance that is implicit in SHAP and related methods, show that any method that reduces a feature to a single signed number relative to such a reference cannot separate importance from utility, and give the exact relation between Shapley values and CIU's contextual influence. Second, we show that CIU addresses all five user questions from a single definition, for individual features as well as for \textit{intermediate concepts} in the user's own vocabulary. Third, by direct comparison with SHAP on credit-scoring and house-price benchmarks, we show that important features and concepts frequently have near-zero SHAP values, so that the divergence between importance and influence is common rather than a corner case.

% ------------------------------------------------------------
% FIGURE 1: CIU core mathematics as an annotated diagram
% ------------------------------------------------------------
% This figure presents the three core definitions of CIU
% geometrically, tying equations to the IO-plot geometry.
% Intended to appear early in the Theory section.
% ------------------------------------------------------------

% ------------------------------------------------------------
% FIGURE 2: IO plots for the wealth example
% ------------------------------------------------------------
% Three panels: salary, savings, debt.
% Generated by ciu_vs_shap_wealth.py (Supplementary Code S1).
% ------------------------------------------------------------

% ------------------------------------------------------------
% FIGURE 3: PI plot + SHAP side by side (wealth example)
% ------------------------------------------------------------

\begin{figure}[t]
\centering
\resizebox{\linewidth}{!}{%
\begin{tikzpicture}[
    >=Stealth,
    font=\small,
    axis/.style={thick, ->},
    bracket/.style={very thick, color=ciblue},
    dotmark/.style={circle, fill=ciorange, draw=white,
                    line width=1pt, inner sep=2.2pt},
    dashed line/.style={dashed, thick, gray!60},
    lbl/.style={font=\footnotesize, inner sep=2pt},
    box/.style={draw=gray!40, rounded corners=3pt,
                fill=gray!6, inner sep=6pt, align=left},
    note/.style={font=\footnotesize, color=black!70}
  ]

% ---- IO plot: stretched vertically (yscale) and centred on the stack of
%      definition boxes (stack centre at y = 1.47 cm; plot centre at y = 2.8)
\begin{scope}[yshift=-2.45cm, yscale=1.4]

% ---- Axes ----
\draw[axis] (0,0) -- (7.6,0) node[right] {$x_{\{i\}}$};
\draw[axis] (0,0) -- (0,5.9) node[above] {$y_j$};

% ---- Global ymin / ymax (light, labelled right of the global bracket) ----
\draw[gray!40, dashed] (0, 0.3) -- (7.25, 0.3);
\draw[gray!40, dashed] (0, 5.4) -- (7.25, 5.4);
\draw[gray!50, very thick] (7.25, 0.3) -- (7.25, 5.4);
\draw[gray!50, very thick] (7.1, 0.3) -- (7.4, 0.3)
  node[lbl, right, black!65] {$\ymin_{j,\{I\}}$};
\draw[gray!50, very thick] (7.1, 5.4) -- (7.4, 5.4)
  node[lbl, right, black!65] {$\ymax_{j,\{I\}}$};

% ---- Contextual ymin / ymax (labelled left of the y axis) ----
\draw[cired,  dashed, thick] (0, 0.9) -- (6.8, 0.9);
\draw[cigreen, dashed, thick] (0, 4.9) -- (6.8, 4.9);
\node[lbl, left, cired]   at (0, 0.9) {$\ymin_{j,\{i\}}$};
\node[lbl, left, cigreen] at (0, 4.9) {$\ymax_{j,\{i\}}$};

% ---- Neutral line (reference utility) ----
\draw[cigray, dashed] (0, 2.9) -- (6.4, 2.9);
\node[lbl, left, black!65] at (0, 2.9) {$u^{\mathrm{ctr}}_{j,\{i\}}$};

% ---- IO curve (schematic, not data) ----
\draw[ciblue, thick, smooth]
  plot[tension=0.5] coordinates {
    (0.3, 0.9) (1.2, 1.4) (2.2, 2.2)
    (3.5, 2.8) (4.8, 3.5) (6.0, 4.6) (6.8, 4.9)
  };

% ---- Instance ----
\draw[dashed line] (3.5, 0) node[below, black!75] {$x_{\{i\}}(x)$} -- (3.5, 2.8);
\node[dotmark] (dot) at (3.5, 2.8) {};
\node[lbl, below right=1pt and 2pt of dot] {$y_j(x) = f(x)$};

% ---- CI bracket and CU tick ----
\draw[bracket] (6.6, 0.9) -- (6.6, 4.9);
\draw[bracket] (6.4, 0.9) -- (6.8, 0.9);
\draw[bracket] (6.4, 4.9) -- (6.8, 4.9);
\draw[ciorange, very thick] (6.4, 2.8) -- (6.8, 2.8);

% arrow start points (inside the scaled scope)
\coordinate (ciA)  at (6.75, 3.9);
\coordinate (cuA)  at (6.85, 2.8);
\coordinate (phiA) at (4.5, 2.9);
\end{scope}

% ====================================================
% Definition boxes, stacked so that they cannot overlap
% ====================================================
\node[box, anchor=north west] (cibox) at (9.0, 6.1) {%
  \begin{minipage}{6.6cm}\raggedright
    \textbf{Contextual Importance (CI)}\\[3pt]
    $\displaystyle \omega_{j,\{i\},\{I\}}(x) =
      \frac{\umax_{j,\{i\}}(x) - \umin_{j,\{i\}}(x)}
           {\umax_{j,\{I\}}(x) - \umin_{j,\{I\}}(x)}$\\[3pt]
    {\footnotesize\color{black!70}
     $\umax_{j,\{i\}}$ ($\umin_{j,\{i\}}$): highest (lowest) $u_j(y_j)$
     achievable by varying $x_{\{i\}}$ in context.
     When $\{i\}=\{I\}$, $\omega=1$ (Corollary~\ref{cor:joint}).}
  \end{minipage}};

\node[box, below right=3mm and 0mm of cibox.south west] (cubox) {%
  \begin{minipage}{6.6cm}\raggedright
    \textbf{Contextual Utility (CU)}\\[3pt]
    $\displaystyle u_{j,\{i\}}(x) =
      \frac{u_j(x) - \umin_{j,\{i\}}(x)}
           {\umax_{j,\{i\}}(x) - \umin_{j,\{i\}}(x)}$\\[3pt]
    {\footnotesize\color{black!70}
     Where does the current output sit between the worst and best
     achievable utility? CU\,$\in[0,1]$: 0\,=\,worst, 1\,=\,best.
     Valid for any $u_j(y_j)$, including non-monotone or decreasing.}
  \end{minipage}};

\node[box, below right=3mm and 0mm of cubox.south west] (phibox) {%
  \begin{minipage}{6.6cm}\raggedright
    \textbf{Contextual influence} ($\phi$, cf.\ SHAP)\\[3pt]
    $\displaystyle \phi_{j,\{i\}}(x) =
      \omega_{j,\{i\}}(x)\,
      \bigl(u_{j,\{i\}}(x) - u^{\mathrm{ctr}}_{j,\{i\}}\bigr)$\\[3pt]
    {\footnotesize\color{black!70}
     $u^{\mathrm{ctr}} = 0.5$: neutral baseline (`averagely good').
     $u^{\mathrm{ctr}} = u_{j,\{i\}}(x^{\mathrm{ctr}})$: contrastive
     explanation. $\phi \in [-u^{\mathrm{ctr}}\omega,\; (1 - u^{\mathrm{ctr}})\,\omega]$.}
  \end{minipage}};

% ---- Connecting arrows from plot to boxes ----
\draw[->, gray!70, thin] (ciA) to[out=0, in=180] (cibox.west);
\draw[->, gray!70, thin] (cuA) to[out=0, in=180] (cubox.west);
\draw[->, gray!70, thin] (phiA) to[out=-60, in=180] (phibox.west);

\end{tikzpicture}%
}

\caption{%
  \textbf{Core definitions of CIU, illustrated geometrically.}
  The input--output (IO) plot shows the model output $y_j = f(x)$ as
  a single feature $x_{\{i\}}$ varies while all other feature values
  are held at those of the explained instance $x$ (vertical dashed
  line).
  \textit{Contextual Importance} (CI, blue bracket) is the ratio of
  the output range achievable by varying $x_{\{i\}}$ to the range
  achievable by varying all features $x_{\{I\}}$.
  \textit{Contextual Utility} (CU, orange tick) is the normalised
  position of the current output within that range.
  \textit{Contextual Influence} $\phi$ combines both into a signed
  quantity comparable to SHAP attributions, but with a known range.
  Crucially, all three quantities can be read directly from the IO
  plot --- no surrogate model is involved.
  In the formal definition (see Methods), CI and CU are defined on a
  utility function $u_j(y_j) \in [0,1]$ that expresses how desirable
  output $y_j$ is for the explainee. For classification, this is
  typically the probability of the favourable class, and for regression
  an affine rescaling such as
  $u_j(y_j) = (y_j - \ymin_{j,\{I\}}) / (\ymax_{j,\{I\}} - \ymin_{j,\{I\}})$,
  as in the wealth example.%
}
\label{fig:ciu-math}
\end{figure}
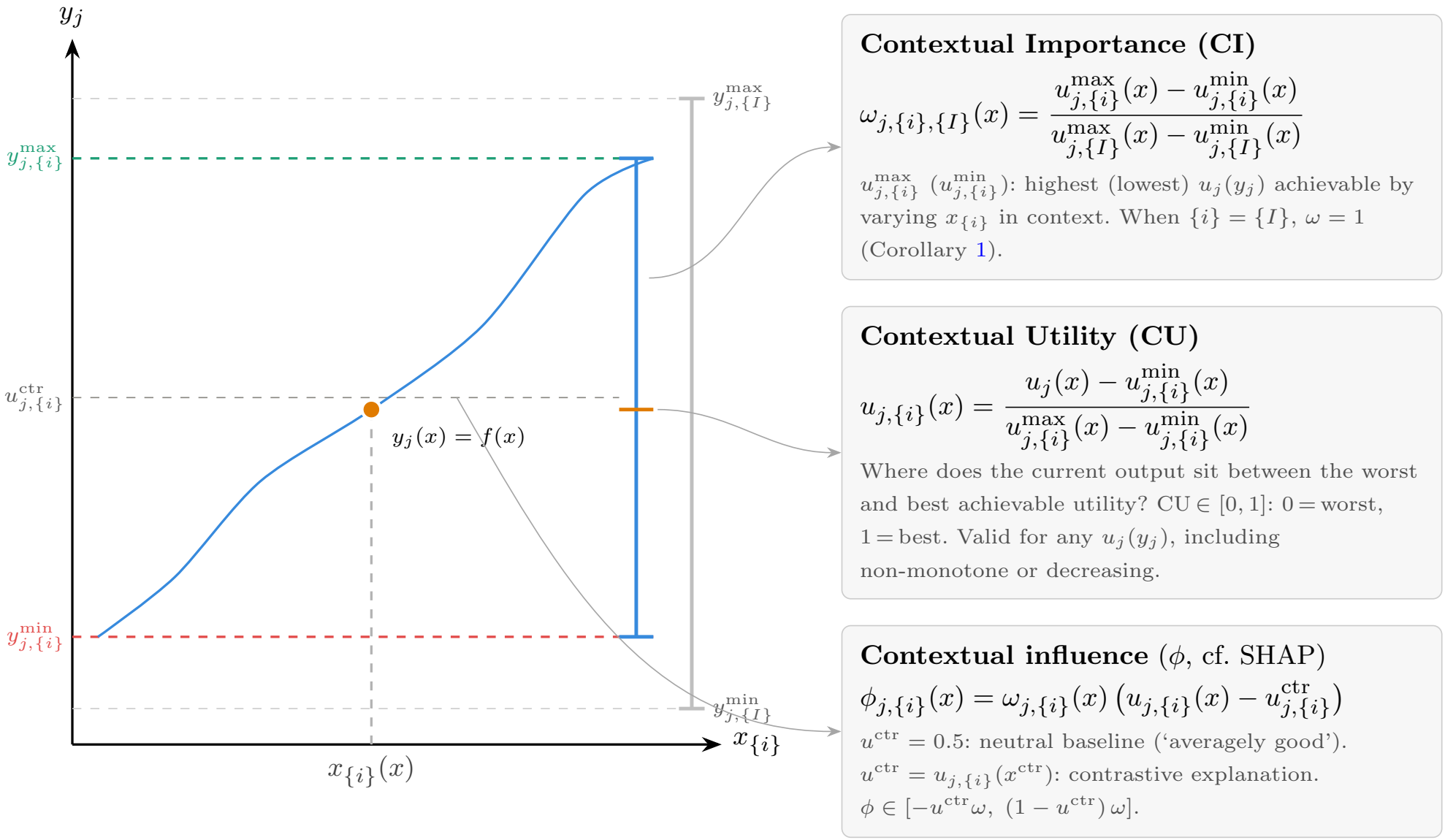

\section*{Results}

\subsection*{Additive feature attribution and the reference instance}

SHAP belongs to the dominant family of instance-level, post-hoc, model-agnostic XAI methods called additive feature attribution (AFA) methods. LIME~\cite{Ribeiro2016} is another prominent AFA method. Lundberg and Lee~\cite{Lundberg2017} define AFA methods as those whose explanation model $g$ of a model $f$ is linear in binary variables:
\begin{equation}
  g(z') \;=\; \phi_0 + \sum_{i=1}^{M} \phi_i z'_i,
  \qquad z' \in \{0,1\}^M,
  \label{eq:afa-definition}
\end{equation}
where $z'_i = 1$ means that (simplified) feature $i$ is present, taking its value in the explained instance $x$, and $z'_i = 0$ that it is absent. The attribution of feature $i$ is $\phi_i \in \mathbb{R}$, written $\phi_i(x)$ for the explained instance $x$, and $\phi_0$ is a baseline output against which $f(x)$ is compared. %is the output when all features are absent. 
For tabular data, the simplified features are usually the $N$ input features themselves, so that $M = N$. The explained instance corresponds to $z' = \mathbf{1}$, so the local-accuracy property $f(x) = g(\mathbf{1})$ of~\cite{Lundberg2017} %--- satisfied exactly by SHAP and approximately by LIME --- 
gives
\begin{equation}
  \sum_{i=1}^{M} \phi_i \;=\; f(x) - \phi_0 .
  \label{eq:afa-decomposition}
\end{equation}
For SHAP, absent features are replaced by values from a background dataset, either independently of the values of the present features in $x$ (interventional SHAP) or conditionally on them (conditional SHAP)~\cite{Janzing_AISTATS_2020,Chen_TrueToModel_2020}. In both cases $\phi_0 = \mathbb{E}[f(X)]$, the mean model output over the background dataset. %For LIME, it is the output of the local surrogate model with all interpretable components absent. %Shapley values are the only AFA attributions that satisfy local accuracy, missingness and consistency~\cite{Lundberg2017}. They describe the model itself only for interventional SHAP: with conditional SHAP, a feature that the model does not use can receive a non-zero attribution~\cite{Janzing_AISTATS_2020,Chen_TrueToModel_2020}. SHAP is by far the most widely used AFA method. The analysis and experiments below therefore use SHAP to represent AFA methods.
The notion of a reference instance, defined next, applies to most AFA methods. The analysis and experiments below focus on SHAP, the most widely used and best-founded of them.

\begin{definition}[Reference instance]
\label{def:reference-instance}
A \textit{reference instance} $x^{\mathrm{ref}}$~\cite{Framling_EXTRAAMAS_2026} is an instance for
which $\phi_i(x^{\mathrm{ref}}) = 0$ for all features $i$.
\end{definition}

For interventional SHAP with a linear model, $x^{\mathrm{ref}}$ is the instance whose every feature takes its expected value under the background distribution, and $f(x^{\mathrm{ref}}) = \phi_0$. For nonlinear models, $f(\mathbb{E}[X])$ generally differs from $\phi_0 = \mathbb{E}[f(X)]$, so the mean instance is not a reference instance, and reference instances need not be unique. For $f(x) = x_1 x_2$ with independent features of means $\mu_1$ and $\mu_2$, for example, interventional SHAP gives $\phi_1 = \tfrac{1}{2}(x_1 - \mu_1)(x_2 + \mu_2)$ and $\phi_2 = \tfrac{1}{2}(x_2 - \mu_2)(x_1 + \mu_1)$. Both vanish at $(\mu_1, \mu_2)$, but also at $(-\mu_1, -\mu_2)$, which may however lie outside the range of the data.

SHAP visualisations such as force and waterfall plots display the baseline output $\phi_0$, but not the reference instance: the feature values against which the explained instance is implicitly compared are not part of the explanation. Yet the reference instance has two consequences. First, the sign and magnitude of every attribution depend on it, and SHAP implementations can make different choices --- mean, median, a fixed baseline or a distribution --- that yield mutually incompatible explanations for the same model and instance~\cite{SundararajanNajmi_ICML_2020,MerrickTaly_CDMAKE_2020,Chen_TrueToModel_2020,Covert_JMLR_2021,CanhaEtAl_ACM_CompSurveys_2025}. Gradient-based AFA methods with zero or noise baselines behave in the same way~\cite{Sundararajan_IG_ICML_2017,Sturmfels_Distill_2020,Framling_xAI_conf_2023}. Second, when $x$ is close to $x^{\mathrm{ref}}$ in some feature, that feature's attribution is near zero, however important the feature is. This is not an estimation error: it is the correct answer to the question AFA methods ask, but often not to the question the user has in mind~\cite{Kumar_ICML_2020,Bilodeau_PNAS_2024}.

\subsection*{Contextual Importance and Utility}

CIU was introduced in 1992~\citep{framling_DEA_1992} and formalised in 1995--1996~\citep{Framling1995,Framling1996a,Framling1996b} as a method to justify the recommendations of decision support systems in a model-agnostic way. CIU is grounded in Multi-Attribute Utility Theory (MAUT)~\cite{Keeney1993}, which models preferences as an aggregation of utility functions over individual attributes. 
CIU provides two bounded quantities for every feature or group of features: Contextual Importance (CI) and Contextual Utility (CU). Both lie in $[0,1]$ and both carry a direct meaning.

%Shapley-value explanations of multi-criteria decision models have also been proposed~\cite{Labreuche_IJCAI_2018}, but they again attribute influence relative to a reference. A formal treatment is given in~\cite{Framling_CIU_Theory_AI2022}, and the definitions are restated in Methods section.

CIU operates on a utility $u_j(y_j) \in [0,1]$ of model output $j$. For classification, the probability of the favourable class can be used directly. For regression, an affine rescaling of the output range is often appropriate. The utility need not be monotone: for a model predicting comfort based on room temperature, $u_j$ may be close to 1 at $23\,^{\circ}$C and close to 0 at both $5\,^{\circ}$C and $40\,^{\circ}$C. Such utilities are meaningful on their own scale, whereas `$8\,^{\circ}$C warmer than average', which is what an influence value expresses, says little. The utility can also be chosen to match the preferences of the explainee, the person receiving the explanation~\cite{Miller_ArtificialIntelligence_2019,Rohlfing2021}, without changing the model. 

For a set of one or more features, written $\{i\}$, let $\umin_{j,\{i\}}(x)$ and $\umax_{j,\{i\}}(x)$ be the lowest and highest output utility that can be reached by varying $\{i\}$ while all other features keep their values in $x$. \textit{Contextual Importance} is the width of this range relative to the range obtained by varying a larger set $\{I\}$, typically all features.  \textit{Contextual Utility} is the position of the current output within the CI range (Fig.~\ref{fig:ciu-math}; Eqs.~\eqref{eq:ci} and~\eqref{eq:cu}). The two are orthogonal: CI says how much a feature \emph{could} matter in this context, CU how favourable its current value is for the output utility. CI and CU can be combined into a \textit{contextual influence} value, comparable with AFA attributions:
\begin{equation}
  \phi_{j,\{i\}}(x) \;=\;
    \omega_{j,\{i\}}(x)
    \bigl( u_{j,\{i\}}(x) - u^{\mathrm{ctr}}_{j,\{i\}} \bigr),
  \label{eq:phi}
\end{equation}
where $\omega$ denotes CI, $u_{j,\{i\}}$ denotes CU and the reference utility $u^{\mathrm{ctr}}$ is set explicitly: $0.5$ for an `averagely favourable' baseline, or the CU of another instance for a contrastive explanation. Because CI, CU and $u^{\mathrm{ctr}}$ all lie in $[0,1]$, $\phi$ lies in $[-u^{\mathrm{ctr}}\omega,\,(1-u^{\mathrm{ctr}})\,\omega]$, and thus always in $[-1,1]$. %For $u^{\mathrm{ctr}} = 0.5$, this gives $|\phi| \leq \omega/2$.

All three quantities can be read from an input--output (IO) plot (Fig.~\ref{fig:io-wealth}): CI is the height of the output bracket relative to the range obtained by varying all features, and CU the position of the current output within that bracket. The explanation is thus the computation made visible, and every value can be checked against the model's own outputs, with no surrogate model in between. CIU applies identically to any set of features $\{i\}$ and $\{I\}$. 

An \textit{intermediate concept} (IC) is a named set of features that corresponds to a notion in the explainee's own vocabulary, such as `credit history'~\cite{Framling1996b,Framling_CIU_Theory_AI2022}. ICs can contain other ICs, and several vocabularies can be defined for the same model without retraining it. The CI and CU of an IC are obtained by varying all its features jointly, so that explanations can be given at any level of abstraction, with values that remain in $[0,1]$ and are directly comparable across levels. Group attributions from summed Shapley values or Owen values~\cite{Owen_1977} still measure deviation from the reference instance, and Owen values also depend on how all other features are grouped, whereas the CI and CU of an intermediate concept depend only on its own features and on the context $\{I\}$.

\subsection*{Relation between contextual influence and Shapley values}

\begin{proposition}[Contextual influence and Shapley values]
\label{prop:afa-special-case}
Consider one model output with a utility that is affine in that output,
and an instance $x^{\mathrm{ref}}$ used as baseline, which is then a
reference instance (Definition~\ref{def:reference-instance}). Let $\phi_{j,\{i\}}(x)$ be
CIU's contextual influence of feature $i$ (Eq.~\eqref{eq:phi}), with the
reference utility set to the CU that feature $i$ would have at its
reference value while all other features keep their values in $x$,
$u^{\mathrm{ctr}}_{j,\{i\}} = u_{j,\{i\}}(x_{-i}, x^{\mathrm{ref}}_i)$.
\begin{list}{}{\setlength{\leftmargin}{2.2em}\setlength{\labelwidth}{1.6em}\setlength{\labelsep}{0.6em}\setlength{\itemsep}{2pt}\setlength{\topsep}{4pt}\setlength{\parsep}{0pt}}
\item[(a)] For any model, $\phi_{j,\{i\}}(x) = c\,\Delta_i$, where
$\Delta_i = f(x) - f(x_{-i}, x^{\mathrm{ref}}_i)$ is the marginal
contribution of feature $i$ in the context of $x$ and the constant $c$
is the same for every feature.
\item[(b)] For additive models, $\Delta_i$ is the Shapley value of feature $i$
with $x^{\mathrm{ref}}$ as baseline, so that Shapley values and
contextual influences coincide up to the constant $c$.
\item[(c)] For models with interactions, the Shapley value of feature $i$ is a
weighted average of such contextual influences, each evaluated at a
\textit{hybrid instance}, which takes the values of $x$ for feature $i$
and a coalition of the other features, and those of
$x^{\mathrm{ref}}$ otherwise. It then
generally differs from $\phi_{j,\{i\}}(x)$.
\end{list}
\end{proposition}

The proof is given in Methods, which also covers SHAP values averaged over a background dataset.

The relation runs one way only: Shapley values follow from CIU's quantities, whereas CI and CU cannot be recovered from an AFA attribution. A near-zero attribution arises in three situations that call for different responses. The feature may be unimportant in this context (low CI). It may be important, but with a value that happens to equal the reference (high CI, CU~$\approx u^{\mathrm{ctr}}$), as for salary in the wealth example. Or, for an intermediate concept whose AFA attribution is the sum of those of its features, positive and negative contributions of the features may cancel out~\cite{Framling_EXTRAAMAS_2026}. CI and CU, obtained by varying the concept's features jointly, involve no such sum. AFA methods present all three identically, whereas the Potential Influence (PI) plot of CI and CU (Fig.~\ref{fig:pi-wealth}) distinguishes them at a glance.

In CIU, CI and CU are determined by the model, the instance and explicitly stated feature ranges, and the only reference, $u^{\mathrm{ctr}}$, is an explicit parameter that can be changed without recomputing CI and CU.

\subsection*{Answering the five questions}

Understanding an AI decision is not a single act but a family of related inquiries: human explanation is dialogical, proceeding through follow-up questions rather than a one-time handover~\cite{Miller_ArtificialIntelligence_2019,Rohlfing2021}. The five questions mentioned in the Introduction --- \emph{why}, \emph{why not}, \emph{what if}, \emph{how to} and \emph{why A rather than B} --- cover the explanation types that the XAI literature has recognised, usually in isolation~\cite{LimDey_UbiComp_2009,SokolFlach_KI_2020,LiaoEtAl_CHI_2020,Framling_sXAIbook_Generation_Chapter_2026}. We answer each for the wealth example of the Introduction (Fig.~\ref{fig:io-wealth}). Table~\ref{tab:question-coverage} summarises how different methods cover the same questions.

\paragraph{Why?}
For `Why am I as wealthy as I am?', the \emph{absolute} answer weights favourable values by importance, CI\,$\times$\,CU, indicated by the solid bar of the PI plot (Fig.~\ref{fig:pi-wealth}). The low debt contributes the most (CI~$= 0.24$, CU~$= 0.85$, CI\,$\times$\,CU~$= 0.20$), followed by the average salary (CI~$= 0.32$, CU~$= 0.49$, product $0.16$), whereas the low savings contribute little, although savings is the most important feature ($0.44 \times 0.10 = 0.04$). The \emph{relative} answer --- how each feature shifts the output from a reference --- is given by $\phi$ (Eq.~\eqref{eq:phi}): $\phi \approx 0$ for salary because its CU is close to 0.5, $\phi = -0.18$ for savings and $\phi = +0.08$ for debt. SHAP gives the same directions for savings and debt but exactly zero for salary (Fig.~\ref{fig:shap-wealth}), answering only the relative question.

\paragraph{Why not?}
The complementary question, `Why am I not wealthy?', is answered by the same CI and CU with inverted logic: unfavourable values weighted by importance, CI\,$\times$\,(1\,$-$\,CU), which is the unfilled part of each CI bar in the PI plot. Savings dominates ($0.44 \times 0.90 = 0.40$), followed by the merely average salary ($0.16$), while debt hardly counts ($0.04$). For a classifier, \emph{why class A?} and \emph{why not class B?} are read in the same way from the CIU explanations of outputs A and B. With more than two classes these differ, because a value can be unfavourable for B without being favourable for A. %AFA methods answer \emph{why} and \emph{why not} only as the positive and negative parts of one signed vector relative to the reference. Salary, with an attribution of exactly zero, appears in neither --- although it accounts for $0.16$ in both answers.

\paragraph{What if?}
The IO plot (Fig.~\ref{fig:io-wealth}) answers this question one feature at a time: raising salary from 109k to its maximum of 200k would raise predicted wealth linearly from 68k to about 123k. The PI plot answers it for all features at once: the unfilled part of each CI bar is what changing that feature value alone could still gain, so wealth would increase most efficiently through savings. The filled part again shows potential loss if changing the feature value. 

\paragraph{How to?}
Counterfactual methods search for minimally modified instances that achieve a desired output~\cite{Wachter_HJLT_2018,Mothilal_FAT_2020,Brughmans_DMKD_2024}. They provide a \emph{what}, not a \emph{why}. A contrastive CIU explanation of the actual instance against such a counterfactual shows which of the changes produce the new outcome, and by how much (Fig.~\ref{fig:pi-contrastive}).

\paragraph{Why A rather than B?}
`Why is my neighbour wealthier than me, although I have less debt?' Setting $u^{\mathrm{ctr}}_{j,\{i\}}$ in Eq.~\eqref{eq:phi} to the CU values of a comparison instance $x^{\mathrm{ctr}} = x^B$ shows how each feature contributes to the difference between $x^A$ and $x^B$~\cite{Framling_CIU_Theory_AI2022}. For a neighbour with predicted wealth 118k (Fig.~\ref{fig:pi-contrastive}), savings accounts for most of the gap ($\phi = -0.13$), followed by salary ($-0.07$), while the lower debt of $x^A$ partly offsets them ($+0.06$). CI and CU also show why: savings matters most (CI~$= 0.44$), and the savings of $x^A$ are far less favourable than those of $x^B$ (CU~$= 0.10$ versus $0.40$). SHAP with $x^B$ as the only background instance~\cite{SundararajanNajmi_ICML_2020} also gives one signed number per feature, comparable to $\phi$. What it lacks is the CI and CU behind that number: a feature on which $x^A$ and $x^B$ agree receives zero, whether it is decisive for both or irrelevant to both, whereas CI distinguishes the two. The contrastive PI plot (Fig.~\ref{fig:pi-contrastive}) shows both: the gap between the filled part of a bar for $x^A$ and the tick for $x^B$ is the contrastive influence, and the unfilled part of the bar is what the feature could gain in total, $0.40$ for savings against a gap of $0.13$.
%SHAP can be made contrastive by using $x^B$ as its single reference~\cite{SundararajanNajmi_ICML_2020}, which evaluates the model at hybrid instances combining the feature values of $x^A$ and $x^B$. This is the counterpart of setting $u^{\mathrm{ctr}}$ to the CU of $x^B$ (Proposition~\ref{prop:afa-special-case}). The result is, however, again one signed number per feature: a feature on which $x^A$ and $x^B$ agree receives zero, whether it is decisive for both or irrelevant to both. Subtracting the standard SHAP vectors of the two instances gives proportional contributions only for additive models such as this one, not in general.

\begin{table}[t]
\caption{Coverage of user explanation questions by XAI method.
  \checkmark\ = question answered, $\circ$ = partially addressed,
  $\times$ = structurally impossible with the method as defined.
  AFA = additive feature attribution methods (SHAP, LIME and
  variants). CF = counterfactual methods (e.g.\ DiCE~\cite{Mothilal_FAT_2020}, NICE~\cite{Brughmans_DMKD_2024}).
  \emph{Why?} and \emph{Why not?} are answered by the same
  explanation with inverted logic, and are split into an absolute
  form (importance and utility separately) and a relative form
  (deviation from a reference, which for AFA methods means the positive
  and negative attributions). For SHAP, \emph{What if?} is addressed only indirectly, by
  dependence plots, which show how attributions vary with a feature's
  value across instances, not how the output of the explained instance
  would change. CF methods address it in part, by finding alternative
  values that change the outcome.}
\label{tab:question-coverage}
\centering
\begin{tabular}{lccc}
\toprule
\textbf{Question} & \textbf{AFA (e.g.\ SHAP)} & \textbf{CF methods}
  & \textbf{CIU} \\
\midrule
Why? / Why not?\ (absolute: CI and CU) & $\times$ & $\times$ & \checkmark \\
Why? / Why not?\ (relative: influence) & \checkmark & $\times$ & \checkmark \\
What if?                     & $\circ$ & $\circ$     & \checkmark \\
How to?                      & $\times$ & \checkmark  & $\circ$    \\
Why A rather than B?         & $\circ$ (SHAP only) & $\times$  & \checkmark \\
\bottomrule
\end{tabular}
\end{table}

\subsection*{Empirical demonstration}

The empirical demonstration is performed with two kinds of tabular prediction benchmark tasks: binary classification with a random forest on German Credit~\cite{Hofmann1994_UCI_GermanCredit} (1,000 applicants and 20 features, cross-validated accuracy 75\%) and regression with gradient boosting on Ames Housing~\cite{DeCock_Ames_2011} (2,930 sales and 80 features, cross-validated RMSE 25,400 USD, or 14\% of the mean sale price). With 20 and 80 features, explanations at feature level would be too long to read, so we explain at the level of intermediate concepts that reflect a domain expert's vocabulary. %The definitions are those used for single features above, with $\{i\}$ containing all features of a concept.

\begin{figure}[!tbp]
  \centering
  \begin{subfigure}[b]{0.48\textwidth}
    \includegraphics[width=\linewidth]{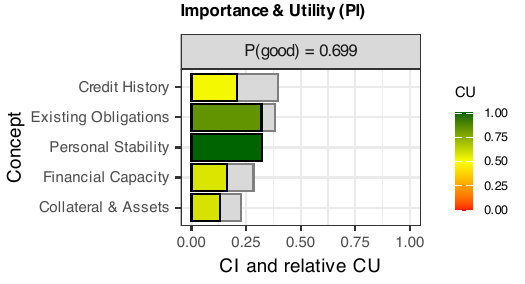}
    \caption{}
    \label{fig:german-pi-vs-influence}
  \end{subfigure}\hfill
  \begin{subfigure}[b]{0.48\textwidth}
    \includegraphics[width=\linewidth]{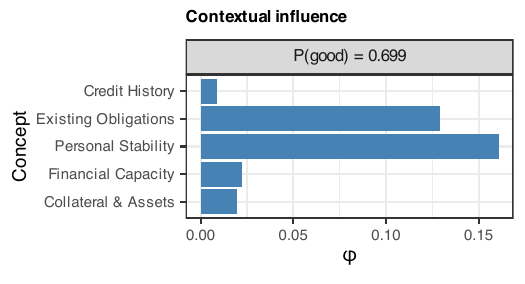}
    \caption{}
    \label{fig:german-influence}
  \end{subfigure}\\[2pt]
  \begin{subfigure}[b]{0.48\textwidth}
    \includegraphics[width=\linewidth]{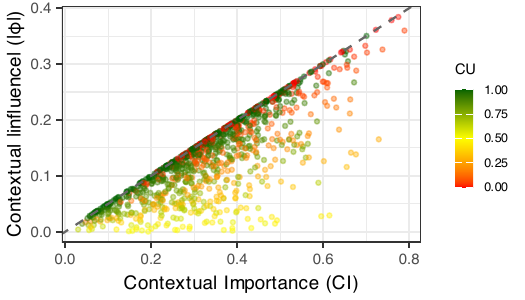}
    \caption{}
    \label{fig:german-ci-vs-influence}
  \end{subfigure}\hfill
  \begin{subfigure}[b]{0.48\textwidth}
    \includegraphics[width=\linewidth]{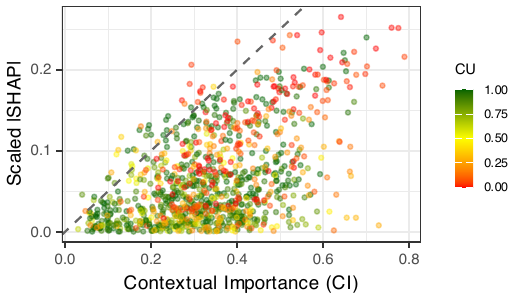}
    \caption{}
    \label{fig:german-ci-vs-shap}
  \end{subfigure}\\[2pt]
  \begin{subfigure}[b]{0.48\textwidth}
    \includegraphics[width=\linewidth]{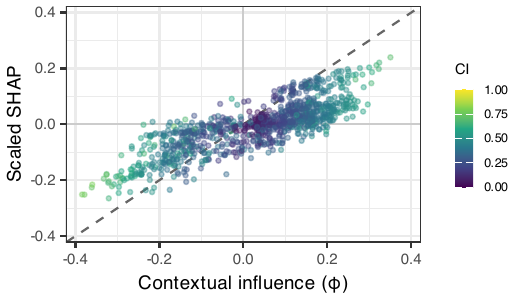}
    \caption{}
    \label{fig:german-phi-vs-shap}
  \end{subfigure}\hfill
  \begin{subfigure}[b]{0.48\textwidth}
    \includegraphics[width=\linewidth]{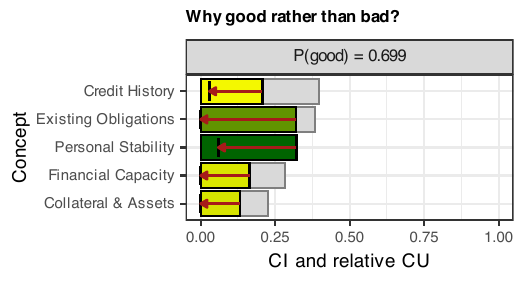}
    \caption{}
    \label{fig:german-why-a-not-b}
  \end{subfigure}
  \caption{\textbf{Importance versus influence for German Credit
           (random forest, Traditional Banking vocabulary).}
           \textbf{a},~PI plot (grey bar = CI, coloured bar =
           CI\,$\times$\,CU, colour = CU) for an applicant with
           $\hat{p}_{\mathrm{good}} = 0.70$, close to the population
           average, with concepts sorted by CI.
           \textbf{b},~Contextual influence $\phi$ with
           $u^{\mathrm{ctr}} = 0.5$ for the same applicant, with rows as
           in \textbf{a}.
           \textbf{c},~CI versus $|\phi|$ for all concepts in 200
           sampled applicants, coloured by CU. The dashed line is the
           envelope $|\phi| = \mathrm{CI}/2$, reached only when CU is 0
           or 1. Points far below it are concepts whose importance is
           invisible to influence.
           \textbf{d},~CI versus Kernel SHAP values for the same pairs,
           summed within each concept and divided by the output range.
           Among pairs with CI~$> 0.1$, the scaled SHAP value is below
           0.02 in 25\% of cases, against 3\% for $\phi$.
           \textbf{e},~$\phi$ versus scaled SHAP for the same pairs,
           coloured by CI. The dashed line is the diagonal.
           \textbf{f},~Contrastive PI plot of the applicant of \textbf{a}
           versus a confidently rejected applicant, bars as in \textbf{a}.
           Ticks mark CI\,$\times$\,CU for the rejected applicant and arrows
           the contrastive influence $\phi$, coloured as in
           Fig.~\ref{fig:pi-contrastive}.}
  \label{fig:german}
\end{figure}

\paragraph{Importance is not influence.}
Figure~\ref{fig:german-pi-vs-influence} explains a German Credit applicant whose predicted probability of good credit, 0.70, is close to the population average. \textit{Credit History} is the most important concept, but its utility is close to 0.5, so its influence is almost zero. \textit{Personal Stability}, only third in importance, has the largest influence because its current value is the best possible in this context. An influence-only view would therefore rank the most important concept last.

\begin{figure}[!tbp]
  \centering
  \begin{subfigure}[b]{0.48\textwidth}
    \includegraphics[width=\linewidth]{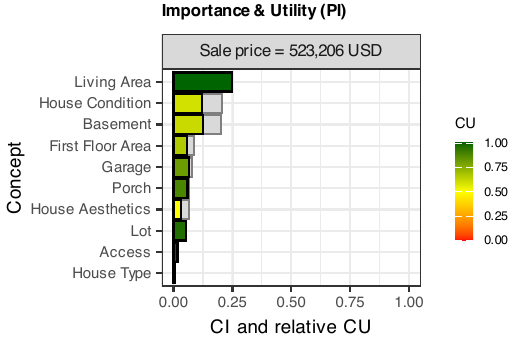}
    \caption{}
    \label{fig:ames-pi-vs-influence}
  \end{subfigure}\hfill
  \begin{subfigure}[b]{0.48\textwidth}
    \includegraphics[width=\linewidth]{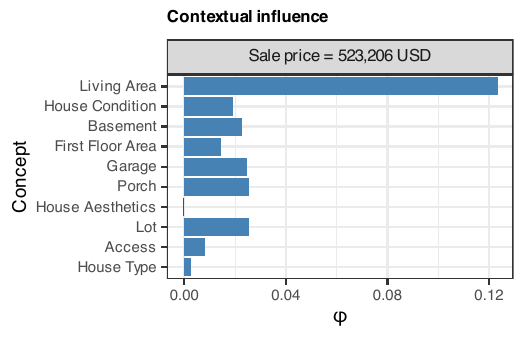}
    \caption{}
    \label{fig:ames-influence}
  \end{subfigure}\\[2pt]
  \begin{subfigure}[b]{0.48\textwidth}
    \includegraphics[width=\linewidth]{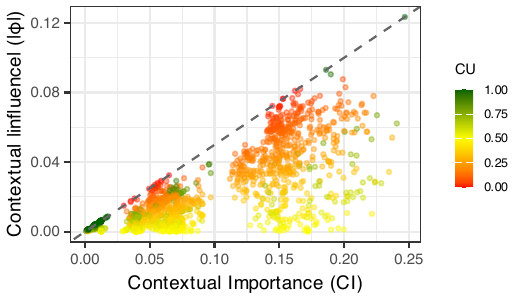}
    \caption{}
    \label{fig:ames-ci-vs-influence}
  \end{subfigure}\hfill
  \begin{subfigure}[b]{0.48\textwidth}
    \includegraphics[width=\linewidth]{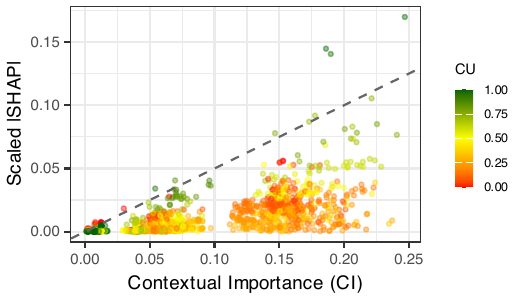}
    \caption{}
    \label{fig:ames-ci-vs-shap}
  \end{subfigure}\\[2pt]
  \begin{subfigure}[b]{0.48\textwidth}
    \includegraphics[width=\linewidth]{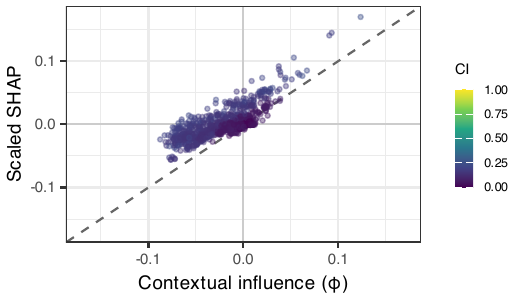}
    \caption{}
    \label{fig:ames-phi-vs-shap}
  \end{subfigure}\hfill
  \begin{subfigure}[b]{0.48\textwidth}
    \includegraphics[width=\linewidth]{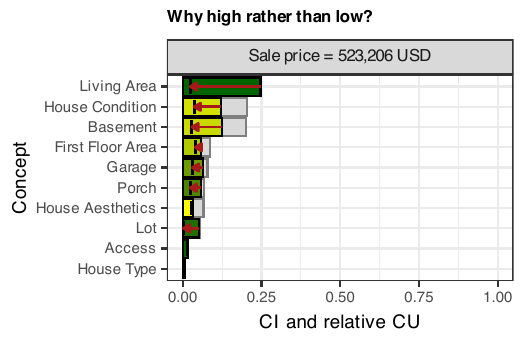}
    \caption{}
    \label{fig:ames-why-a-not-b}
  \end{subfigure}
  \caption{\textbf{Importance versus influence for Ames Housing
           (gradient boosting, Default vocabulary).}
           Panels as in Fig.~\ref{fig:german}.
           \textbf{a},\,\textbf{b},~PI plot and contextual influence for
           a high-value property (predicted price 523,206 USD). Living
           area dominates both views, while \textit{House Condition} and
           \textit{Basement} are important but have intermediate utility
           and hence modest influence.
           \textbf{c},~CI versus $|\phi|$ for all concepts in 200
           sampled properties. Importance is spread over more concepts
           than in German Credit, so CI values and divergences are
           smaller, but the same pattern below the envelope appears.
           \textbf{d},~CI versus scaled Kernel SHAP values. Among pairs
           with CI~$> 0.1$, the scaled SHAP value is below 0.02 in 56\%
           of cases, against 17\% for $\phi$.
           \textbf{e},~$\phi$ versus scaled SHAP.
           \textbf{f},~Contrastive PI plot of the high-value versus a
           low-value property, drawn as in Fig.~\ref{fig:german}f.}
  \label{fig:ames}
\end{figure}

For a high-value Ames property (Fig.~\ref{fig:ames-pi-vs-influence}), above-ground living area dominates both importance and influence, but \textit{House Condition} and \textit{Basement}, the next most important concepts, have intermediate utility and therefore no more influence than \textit{Lot}, \textit{Garage} or \textit{Porch}, which are far less important. Its owner might ask `How can I best increase the value of my house?'. The PI plot answers this directly: \textit{House Condition} and \textit{Basement} have the greatest potential, whereas the living area is already at its most favourable value.

\paragraph{Near-zero SHAP values for important concepts are common.}
To test whether such cases are exceptional, we computed CI, CU and $\phi$ for every concept in 200 randomly sampled instances of each dataset, together with Kernel SHAP values summed within each concept and divided by the output range, which puts them on the scale of $\phi$ (see Methods). Among concept--instance pairs with CI above 0.1, the scaled SHAP value is below 0.02 in 25\% of the German Credit pairs and 56\% of the Ames pairs (Figs.~\ref{fig:german-ci-vs-shap} and~\ref{fig:ames-ci-vs-shap}). For contextual influence with $u^{\mathrm{ctr}} = 0.5$, the corresponding shares are 3\% and 17\% (Figs.~\ref{fig:german-ci-vs-influence} and~\ref{fig:ames-ci-vs-influence}), although $\phi$ is also small whenever CU is close to 0.5 (Extended Data Fig.~\ref{fig:ed-divergence}). The effect is not specific to concepts: for the 20 single features of German Credit, the shares are 41\% for SHAP and 4\% for contextual influence (Extended Data Fig.~\ref{fig:ed-features}). Nor is it an artefact of perturbing features over their full ranges: when each concept takes its values only jointly from observed instances, the SHAP shares are 23\% and 55\% (Extended Data Fig.~\ref{fig:ed-data-ranges}). SHAP values and $\phi$ differ in sign for 20\% and 29\% of the pairs, because they are measured against different references (Figs.~\ref{fig:german-phi-vs-shap} and~\ref{fig:ames-phi-vs-shap}). With SHAP's own reference, contextual influence correlates with SHAP at 0.91 for German Credit and 0.99 for Ames (Extended Data Fig.~\ref{fig:ed-phi-vs-shap}). For the German Credit model, SHAP values are then still only about 60\% as large, because SHAP averages each contribution over many hybrid instances (Proposition~\ref{prop:afa-special-case}c).

\paragraph{Contrastive explanations.}
Figure~\ref{fig:german-why-a-not-b} explains why the applicant of Fig.~\ref{fig:german-pi-vs-influence} is rated good rather than a confidently rejected one, with the latter's CU as $u^{\mathrm{ctr}}$: \textit{Existing Obligations} contributes most, followed by \textit{Personal Stability} and \textit{Credit History}. \textit{Credit History}, with almost no influence relative to $u^{\mathrm{ctr}} = 0.5$ (Fig.~\ref{fig:german-influence}), contributes substantially and still has room for improvement. For Ames (Fig.~\ref{fig:ames-why-a-not-b}), living area is the largest contributor to the price difference between a high-value and a low-value property, followed by \textit{Basement} and \textit{House Condition}.

\paragraph{Vocabulary.}
With a different vocabulary on risk-assessment, the same applicant is explained using different concepts without changing the model, so that an explanation can be adapted to its recipient, such as a loan adviser or a risk officer (Extended Data Fig.~\ref{fig:ed-vocabulary}).

\section*{Discussion}

Every AFA attribution is measured against a baseline output and, where one exists, a reference instance, whose feature values determine the sign and magnitude of the attributions but are not part of the explanation. Collapsing importance and utility into one number relative to that instance loses information that cannot be recovered: an attribution near zero cannot distinguish an unimportant feature from an important feature with an average value, and our comparison with SHAP shows that this situation is common rather than exceptional. `This feature has little influence' and `this feature matters a lot, but its value is average' lead to different decisions: only the second tells the explainee where the outcome could still be changed.

The five questions map directly onto CIU's quantities, whereas AFA methods cannot meet most of them because of the information they discard by construction. The IO plots used here correspond to individual conditional expectation~\cite{Goldstein_ICE_2015} and ceteris paribus~\cite{BiecekBurzykowski_EMA_2021} plots, and CI is related to the range of such a curve, as in importance measures derived from partial dependence~\cite{Friedman_2001,Greenwell_2018}. What CIU adds is utility: the position of the current value within that range, a bounded influence with an explicit reference, and intermediate concepts.

\paragraph{Limitations.}
Perturbation-based estimation of $\umin$ and $\umax$ can generate out-of-distribution samples and unreliable estimates, a challenge shared with KernelSHAP and LIME~\cite{Framling2024}. CIU provides a built-in diagnostic: CI is bounded by definition, so estimated values above 1 flag sampling problems or model instability. Model-specific estimators, analogous to TreeSHAP, would avoid the issue for particular model classes. CI also depends on the ranges over which features are varied, which must therefore be stated, just as SHAP values depend on the background data, although restricting the ranges to observed data changed our results little. Our claims concern which information an explanation contains, not how users interpret it: information that an explanation does not contain cannot be used by any explainee. 

\paragraph{Outlook.}
An earlier study on medical images found CIU explanations more understandable and more supportive of decisions than LIME and SHAP~\cite{Knapic2021}. User studies with the tabular explanations shown here, comparing comprehension, trust calibration and decision quality with CIU and SHAP, would test whether the theoretical advantages carry over to human decision-making.

Work on images continues~\cite{GrundPihlgren_IJCNN_2025}, and extensions to time series, natural language and graph-structured data are ongoing. Furthermore, since CI identifies which features have room for change and CU the direction of improvement, CIU offers a principled starting point for counterfactual search in utility space. 

\section*{Methods}

\subsection*{Definitions of CIU}

Let $f : \mathbb{R}^N \to \mathbb{R}^J$ be any model that can be queried as
$y = f(x)$, where $x \in \mathbb{R}^N$ is the instance to be
explained and $y_j$ is output $j \in \{1, \ldots, J\}$. Where a single output is considered, as for AFA methods and in the proof of Proposition~\ref{prop:afa-special-case}, $f(x)$ denotes that output and $u$ its utility function. Following earlier CIU work, $\{i\}$ and $\{I\}$ denote sets of feature indices, with $\{i\} \subseteq \{I\} \subseteq \{1, \ldots, N\}$. The braces mark them as sets, so $\{i\}$ may contain one or several features, and the lower and upper case indicate that $\{i\}$ is a subset of $\{I\}$. Let $u_j(y_j) \in [0,1]$ be a
utility function that expresses how favourable output $y_j$ is for the explainee, in the sense of MAUT~\cite{Keeney1993}. Any function into $[0,1]$ can be used. For an affine utility $u_j(y_j) = A y_j + b$, such as the identity for a class probability or a rescaling of a regression output to $[0,1]$, CI and CU are the same as when computed directly on $y_j$, except that CU becomes $1 - \mathrm{CU}$ when $A < 0$, as for a house buyer to whom a lower price is better. A non-linear utility can also be used if needed to express more complex preferences. Examples are a monotone calibration such as Platt scaling~\cite{Platt_1999}, which maps classifier scores to probabilities (used for German Credit), diminishing returns of income or wealth, and non-monotone preferences such as what is a comfortable room temperature, whose utility peaks at a comfortable value and decreases in both directions. The same output can thus be explained differently to explainees with different preferences, without changing the model. Let $\umin_{j,\{i\}}(x)$ and
$\umax_{j,\{i\}}(x)$ denote the minimum and maximum utility
achievable by varying the features in $\{i\}$ while all
other features keep their values in $x$, and write $u_j(x)$ for $u_j(y_j(x))$, the utility of the current output (distinct from CU, $u_{j,\{i\}}(x)$, which depends on $\{i\}$). $\ymin_{j,\{i\}}(x)$ and $\ymax_{j,\{i\}}(x)$ denote the minimum and maximum of output $y_j$ under the same variation.

\begin{definition}[Contextual Importance (CI)]
\label{def:ci}
\textit{Contextual Importance} expresses how much the output utility
can change by modifying the features in $\{i\}$, relative to the
range achievable by varying all features in $\{I\}$:
\begin{equation}
  \omega_{j,\{i\},\{I\}}(x) \;=\;
    \frac{\umax_{j,\{i\}}(x) - \umin_{j,\{i\}}(x)}
         {\umax_{j,\{I\}}(x) - \umin_{j,\{I\}}(x)}.
  \label{eq:ci}
\end{equation}
If $\umax_{j,\{I\}}(x) = \umin_{j,\{I\}}(x)$, then
$\omega_{j,\{i\},\{I\}}(x) = 0$. In the main text, $\{I\}$ is the set of all features and $\omega_{j,\{i\}}$ is written for $\omega_{j,\{i\},\{I\}}$.
\end{definition}

\begin{corollary}[Joint importance]
\label{cor:joint}
When $\{i\} = \{I\}$, then
$\omega_{j,\{i\},\{I\}}(x) = 1$ for every output $j$ that is not constant when the features in $\{I\}$ are varied. If, moreover, $\{I\} = \{1,\ldots,N\}$ and $u_j$ maps the global output range onto $[0,1]$, the denominator of
Eq.~\eqref{eq:ci} equals 1 and never needs to be estimated
by sampling.
\end{corollary}

\begin{definition}[Contextual Utility (CU)]
\label{def:cu}
\textit{Contextual Utility} expresses how favourable the current
value(s) of features $\{i\}$ are for obtaining a high output utility:
\begin{equation}
  u_{j,\{i\}}(x) \;=\;
    \frac{u_j(x) - \umin_{j,\{i\}}(x)}
         {\umax_{j,\{i\}}(x) - \umin_{j,\{i\}}(x)}.
  \label{eq:cu}
\end{equation}
If $\umax_{j,\{i\}}(x) = \umin_{j,\{i\}}(x)$, then
$u_{j,\{i\}}(x) = 0$ by convention, which has no effect because CI is then 0. By construction CU $\in [0,1]$, where $0$
signifies the worst possible value of feature set $\{i\}$ in the
current context and $1$ the best possible value.
\end{definition}

\begin{definition}[Contextual influence]
\label{def:phi}
\textit{Contextual influence} (Eq.~\eqref{eq:phi}) expresses the signed effect of features
$\{i\}$ on the output utility relative to a reference utility
$u^{\mathrm{ctr}}_{j,\{i\}} \in [0,1]$. Its range is
$\phi_{j,\{i\}} \in [-u^{\mathrm{ctr}}\,\omega_{j,\{i\}},\; (1 - u^{\mathrm{ctr}})\,\omega_{j,\{i\}}]$.
With $u^{\mathrm{ctr}} = 0.5$ (`averagely good'), $|\phi_{j,\{i\}}| \leq \omega_{j,\{i\}}/2$.
Setting $u^{\mathrm{ctr}} = u_{j,\{i\}}(x^{\mathrm{ctr}})$ for a contrastive instance $x^{\mathrm{ctr}}$, that is, the CU of $x^{\mathrm{ctr}}$ in its own context,
yields a contrastive explanation of why $x$ is better (or worse) than $x^{\mathrm{ctr}}$.
\end{definition}

\paragraph{Intermediate concepts.}
All definitions apply unchanged to any set of features $\{i\}$ in any context $\{I\}$ with $\{i\} \subseteq \{I\}$. Named sets of features (intermediate concepts) can be organised hierarchically. Because $\{i\} \subseteq \{I\}$, importance values remain in $[0,1]$ at every level of the hierarchy, so that explanations at different levels of abstraction are directly comparable.

\subsection*{Proof of Proposition~\ref{prop:afa-special-case}}

Let $u(y) = A y + b$ with $A \neq 0$, and write $x_{-i}$ for the values of all features other than $i$ in $x$, so that $(x_{-i}, x^{\mathrm{ref}}_i)$ is $x$ with feature $i$ set to its value in $x^{\mathrm{ref}}$. With $\{I\}$ the set of all features, the denominator of Eq.~\eqref{eq:ci} is the utility range $U$ over the whole input space, the same for every feature and instance. We assume that $x^{\mathrm{ref}}_i$ lies within the range over which feature $i$ is varied, so that the reference utility lies in $[0,1]$. Taking as reference utility the CU of the reference value $x^{\mathrm{ref}}_i$ in the context of $x$,
\begin{equation*}
  u^{\mathrm{ctr}}_{j,\{i\}} \;=\;
    \frac{u\bigl(f(x_{-i}, x^{\mathrm{ref}}_i)\bigr) - \umin_{j,\{i\}}(x)}
         {\umax_{j,\{i\}}(x) - \umin_{j,\{i\}}(x)},
\end{equation*}
Eqs.~\eqref{eq:phi}, \eqref{eq:ci} and~\eqref{eq:cu} give
\begin{equation*}
  \phi_{j,\{i\}}(x)
    \;=\; \frac{u\bigl(f(x)\bigr) - u\bigl(f(x_{-i}, x^{\mathrm{ref}}_i)\bigr)}{U}
    \;=\; \frac{A}{U}\,\Delta_i,
  \qquad
  \Delta_i = f(x) - f(x_{-i}, x^{\mathrm{ref}}_i),
\end{equation*}
where $\Delta_i$ is the marginal contribution of feature $i$ when all other features take their values in $x$, and $c = A/U$ is the same for every feature (negative when $A < 0$, that is, when a lower output is better). This is part~(a), which holds for any model. The Shapley value of feature $i$ with $x^{\mathrm{ref}}$ as baseline is the weighted average of the marginal contributions $f(x_{S \cup \{i\}}, x^{\mathrm{ref}}_{\overline{S \cup \{i\}}}) - f(x_S, x^{\mathrm{ref}}_{\overline{S}})$ over all coalitions $S$ of the other features, with weights that sum to one~\cite{Lundberg2017,SundararajanNajmi_ICML_2020}. For an additive model $f(x) = \sum_k g_k(x_k)$, every such marginal contribution equals $g_i(x_i) - g_i(x^{\mathrm{ref}}_i) = \Delta_i$, so that $\phi^{\mathrm{SHAP}}_i = \Delta_i = (U/A)\,\phi_{j,\{i\}}(x)$. This holds for nonlinear and non-monotone $g_k$ alike, and for a linear model with coefficients $\beta_i$ it gives $\beta_i (x_i - x^{\mathrm{ref}}_i)$. This is part~(b). In this case CU is also independent of the context, so $u^{\mathrm{ctr}}_{j,\{i\}}$ is simply the CU of $x^{\mathrm{ref}}$ in its own context, as in the contrastive explanation of Definition~\ref{def:phi} with $x^{\mathrm{ctr}} = x^{\mathrm{ref}}$. When the model has interactions, the marginal contributions differ between coalitions, and $\Delta_i$ is only the term with $S$ equal to all other features. Each of the other terms is, however, itself a CIU contextual influence: for the hybrid instance $z^S$ that takes the values of $x$ for the features in $S \cup \{i\}$ and those of $x^{\mathrm{ref}}$ otherwise, the marginal contribution for coalition $S$ equals $(U/A)\,\phi_{j,\{i\}}(z^S)$, with the reference utility taken as above, that is, as the CU of $x^{\mathrm{ref}}_i$ in the context of $z^S$. Shapley values are therefore weighted averages of CIU contextual influences over such hybrid instances, which is part~(c). With interactions, the reference utility used here also differs from that of Definition~\ref{def:phi}, which takes the CU of the contrastive instance in its own context. Marginal (interventional) SHAP values, as estimated by KernelSHAP, are averages of such baseline Shapley values over reference instances drawn from a background dataset~\cite{SundararajanNajmi_ICML_2020}. Since parts~(a) to~(c) hold for each reference instance, they also hold after averaging over them. In part~(a), the average is again a contextual influence with a single reference utility, the mean of $u^{\mathrm{ctr}}_{j,\{i\}}$ over the background instances, because $\phi_{j,\{i\}}(x)$ is affine in $u^{\mathrm{ctr}}_{j,\{i\}}$ (Extended Data Fig.~\ref{fig:ed-phi-vs-shap}). The result does not extend to conditional (observational) SHAP values, whose reference distribution depends on the coalition. Their marginal contributions compare outputs under two different distributions of the remaining features and are in general not differences obtained by changing feature $i$ alone. A feature that the model does not use can thus receive a non-zero conditional SHAP value~\cite{Janzing_AISTATS_2020,Chen_TrueToModel_2020}, whereas its CI and its contextual influence are always zero. In all cases, the AFA attribution is a single number from which CI and CU cannot be recovered separately. A script that verifies parts~(a) to~(c) numerically, to machine precision, on random additive and non-additive models is included in the code repository.

\subsection*{Estimation of CI and CU}
$\umin_{j,\{i\}}$ and $\umax_{j,\{i\}}$ are estimated by perturbing the
features in $\{i\}$ over their value ranges while all other features keep their values in $x$, and recording the minimum and maximum model outputs observed.
For linear models they can be computed exactly from the model
parameters, and efficient model-specific estimators for tree ensembles, analogous to TreeSHAP~\cite{Lundberg_TreeSHAP_2020}, are possible. For general black-box models, random sampling over the feature ranges
is straightforward and is the approach used in the \texttt{ciu}
(R) and \texttt{py-ciu} (Python) packages~\cite{Framling_CIU_AAAI_2021,
Framling2024}. All CIU values in this paper use 1,000 perturbation samples per feature or intermediate concept, which in our experience suffices also when several features are varied jointly. Because sampling may miss the true extremes, especially for models with step-like outputs such as random forests, the estimated range $[\umin_{j,\{i\}}, \umax_{j,\{i\}}]$ can be narrower than the true one, so that CI is underestimated and CU is biased towards the missed extreme. The explained instance is always part of the sample set, so estimated CU remains within $[0,1]$. Unlike AFA methods, CIU requires an optimisation rather than an expectation, so sampling error is one-sided and any optimiser can be used. Restricting the search to the data distribution, rather than the full feature ranges, changes what CI expresses (plausibly achievable rather than possible change) but not the definitions or their interpretation, in contrast to the interventional versus observational choice for Shapley values~\cite{Chen_TrueToModel_2020}.

\subsection*{Wealth model}
The wealth model is a linear function of three features,
$\mathrm{wealth} = 0.6\,\mathrm{salary} + 0.3\,\mathrm{savings} - 0.4\,\mathrm{debt}$, with salary
$\in [20, 200]$k, savings $\in [0, 500]$k and debt $\in [0, 200]$k.
The global output range $[-68, 270]$k is
computed analytically from the corners of the input space, and the utility $u(y) = (y + 68)/(270 + 68)$ maps it to $[0,1]$. The explained instance has
salary at the mean of $10{,}000$ instances drawn uniformly from the box of feature ranges, each feature independently (random seed 42) ($\approx 109$k), which is the SHAP reference value for salary, savings $= 50$k
and debt $= 30$k, giving predicted wealth $68.4$k ($u = 0.40$). The contrastive instance $x^{\mathrm{ctr}}$ (the neighbour $x^B$ of the main text) has salary $= 150$k, savings $= 200$k and debt $= 80$k (wealth $118$k).
Because the model is linear, $\umin$ and $\umax$ are obtained exactly at the ends of each feature's range.
SHAP values are computed with the exact formula for linear models,
$\phi^{\mathrm{SHAP}}_i = \beta_i (x_i - \bar{x}_i)$, where $\beta_i$ is the coefficient of feature $i$ and
$\bar{x}_i$ is the mean of feature $i$ over these $10{,}000$ instances. Dividing these SHAP values (Fig.~\ref{fig:shap-wealth}) by the output range of 338k approximately gives the contextual influence with $u^{\mathrm{ctr}} = 0.5$, because the sample means lie close to the centres of the feature ranges.

\subsection*{Datasets, models and vocabularies}
\paragraph{German Credit.} We used the German Credit data as distributed in the \texttt{rchallenge} R package (1,000 applicants, 20 features, binary target `good'/`bad' credit risk). A random forest (\texttt{randomForest} via \texttt{caret}~\cite{caret}, with 1,000 trees, minimum terminal node size 10, \texttt{mtry} tuned by 10-fold cross-validation, random seed 42) was trained on all instances. Raw random-forest probabilities are vote fractions that change in steps and are pushed towards 0 and 1 on training data. We therefore used Platt scaling~\cite{Platt_1999}, a logistic function of the logit of the vote fraction (clipped to $[1/2T,\, 1-1/2T]$ for $T$ trees) fitted on the out-of-bag votes, as the model output. This calibration is a monotone non-linear utility (see Definitions of CIU). CIU explanations use the probability of `good' credit. Two vocabularies group features into five intermediate concepts each: \textit{Traditional Banking} (Existing Obligations, Personal Stability, Credit History, Collateral \& Assets, Financial Capacity) and \textit{Risk Assessment} (Repayment Willingness, Stability Indicators, Financial Stress, Financial Buffer, Repayment Ability). Traditional Banking covers all 20 features, whereas Risk Assessment covers 11 of them. A vocabulary need not cover every feature: features of no interest to an explainee can be left out or collected in a residual concept. Both vocabularies were proposed by the large language model Claude (Anthropic) at the author's request, and reviewed and defined using the \texttt{igraph} package by the author. They illustrate explanations at the level of concepts and are not presented as validated expert terminology.

\paragraph{Ames Housing.} We used the Ames Housing data~\cite{DeCock_Ames_2011} as prepared by the \texttt{AmesHousing} R package (2,930 sales, 80 features, target sale price). A gradient boosting machine (\texttt{gbm} via \texttt{caret}, default tuning grid, 10-fold cross-validation, random seed 42) was trained on all instances. The utility is the affine rescaling of the predicted sale price to $[0,1]$ over its observed range. The \textit{Default} vocabulary has eight intermediate concepts (House Condition, Basement, Garage, Porch, House Aesthetics, Lot, Access, House Type) and two raw features at the top level (above-ground living area and first-floor area). It was defined by the author by grouping related features and drawing on domain knowledge of buildings. The vocabularies for both datasets are defined as knowledge graphs~\cite{Framling_EXTRAAMAS_2026} with the \texttt{igraph} R package~\cite{Csardi_igraph_2006}, including textual descriptions of all features and of the values of categorical features, and are available on the GitHub pages of the \texttt{ciu} R package.

\paragraph{Instance selection.} The German Credit applicant in Fig.~\ref{fig:german}a was selected automatically: among the 40 instances whose predicted probability is closest to the mean prediction, we chose the one with the most concepts having CI~$> 0.10$ and $|\phi| < 0.02$, breaking ties by the total divergence $\sum (\mathrm{CI} - 2|\phi|)$. In the contrastive explanation (Fig.~\ref{fig:german}f), this applicant is compared with the first correctly classified `bad' applicant in the bottom decile of predicted probabilities. For Ames, the high-value property of Fig.~\ref{fig:ames}a (the low-value property of Fig.~\ref{fig:ames}f) is the first instance in the top (bottom) decile of predictions with a relative prediction error below 5\%.

\paragraph{Divergence analysis.} For each dataset, 200 instances were drawn at random (seed 42), and CI, CU and $\phi$ (with $u^{\mathrm{ctr}} = 0.5$) were computed for every top-level concept. The divergence between the importance and the contextual influence of a concept--instance pair is $\delta = \mathrm{CI} - 2|\phi| = \mathrm{CI}\,(1 - |2\,\mathrm{CU} - 1|)$, the part of CI that $|\phi|$ does not show. Because $|\phi| \leq \mathrm{CI}/2$ for $u^{\mathrm{ctr}} = 0.5$, $\delta$ lies in $[0, \mathrm{CI}]$. It is zero when CU is 0 or 1 and equal to CI when CU $= 0.5$.

\paragraph{Comparison with SHAP.} Kernel SHAP values~\cite{Lundberg2017} were computed with the \texttt{kernelshap} R package~\cite{kernelshap} (version 0.9.1) for the same 200 instances per dataset, on all input features, with 100 randomly drawn instances as background data (seed 43) and default settings. For each instance, the SHAP values of the features belonging to a concept were summed and divided by the output range used by CIU, which is 1 for the probability of `good' credit and the observed range of sale prices for Ames. By Proposition~\ref{prop:afa-special-case}, this puts them on the scale of contextual influence. The thresholds 0.1 for CI and 0.02 for a near-zero value are those used for instance selection. For every combination of a CI threshold between 0.05 and 0.2 and a near-zero threshold between 0.01 and 0.05, the share of near-zero values among important pairs is higher for SHAP than for $\phi$, by a factor of 3 to 11 for German Credit and of at least 1.2 for Ames. For the comparison at the level of single features, CI, CU and $\phi$ were computed for each of the 20 German Credit features and compared with their scaled SHAP values. For contextual influence with SHAP's reference, the values of a concept's features were replaced by those of each of the 100 background instances, with all other features kept at their values in the explained instance, and the mean change in output was divided by the same output range. For the robustness check with data-restricted ranges, the values of a concept's features were taken jointly from each of the same 100 background instances, with all other features kept at their values in the explained instance. $\ymin$ and $\ymax$ were then the lowest and highest outputs among these hybrid instances and the explained instance itself, so that no combination of values within a concept was used that does not occur in the data.

\subsection*{Software}
CIU values were computed with the \texttt{ciu} R
package~\cite{Framling_CIU_AAAI_2021} (version 0.9, available on GitHub, with a CRAN release pending) in R (version 4.6.0). The wealth example uses Python with \texttt{numpy} and \texttt{matplotlib}. It does not require a SHAP library because SHAP values are exact for linear models. Large language models (Claude, Anthropic) were used to assist with code development, verification of the proof of Proposition~\ref{prop:afa-special-case}, and editing of the manuscript. The author reviewed all outputs and takes full responsibility for the content.

\section*{Data availability}

The German Credit and Ames Housing datasets are publicly available, originally from the UCI Machine Learning Repository and from De Cock~\cite{DeCock_Ames_2011}, respectively, and are distributed with the \texttt{rchallenge} and \texttt{AmesHousing} R packages. The data for the wealth example are generated by the code described under Code availability.

\section*{Code availability}

The \texttt{ciu} R package used for all CIU computations in this paper is
available at \url{https://github.com/KaryFramling/ciu}, and earlier versions are available on CRAN.
A Python implementation (\texttt{py-ciu}) is available on PyPI at
\url{https://github.com/KaryFramling/py-ciu}.
All code used to generate the figures in this paper --- including the
wealth toy example (Python) and the German Credit and Ames Housing
empirical demonstrations (R) --- is available at
\url{https://github.com/KaryFramling/CIU_NatureMachineIntelligence_2026}, and all its versions are archived at Zenodo (\url{https://doi.org/10.5281/zenodo.24731290}).

%===============================%%

\bibliography{bib}% common bib file

\section*{Acknowledgements}

This work was supported by Ume{\aa} University and partially by the Wallenberg AI, Autonomous Systems and Software Program (WASP) funded by the Knut and Alice Wallenberg Foundation. The author thanks Gwladys Kelodjou and Gustav Grund Pihlgren for their comments on the manuscript.

\section*{Author contributions}

K.F. conceived the study, developed the theory and the software, performed the analyses and wrote the manuscript.

\section*{Competing interests}

The author declares no competing interests.

% ============================================================
% Extended Data (submitted as separate items; kept here so that
% cross-references resolve and the PDF stays complete)
% ============================================================
\clearpage
\section*{Extended Data}
\setcounter{figure}{0}
\renewcommand{\figurename}{Extended Data Fig.}

\begin{figure}[ht]
  \centering
  \includegraphics[width=\linewidth]{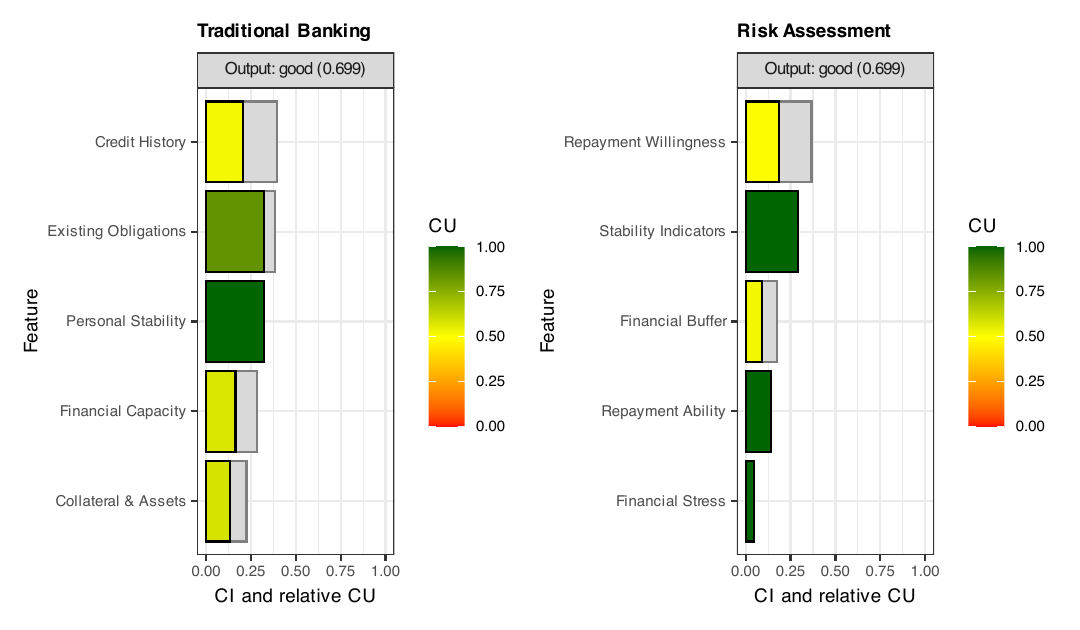}
  \caption{\textbf{The German Credit applicant of Fig.~\ref{fig:german-pi-vs-influence} explained
           with two vocabularies.}
           Left: Traditional Banking; right: Risk Assessment.
           The grouping of the same 20 features into different
           intermediate concepts changes which aspects of the decision
           are emphasised --- under Risk Assessment, \textit{Repayment
           Willingness} is the most important concept, at intermediate
           utility --- without altering the model or retraining any
           surrogate.}
  \label{fig:ed-vocabulary}
\end{figure}

\begin{figure}[ht]
  \centering
  \begin{subfigure}[b]{0.48\textwidth}
    \includegraphics[width=\linewidth]{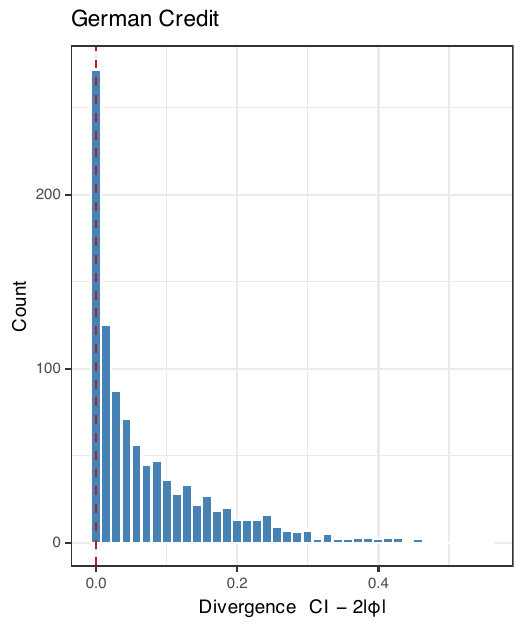}
    \caption{}
    \label{fig:ed-divergence-german}
  \end{subfigure}\hfill
  \begin{subfigure}[b]{0.48\textwidth}
    \includegraphics[width=\linewidth]{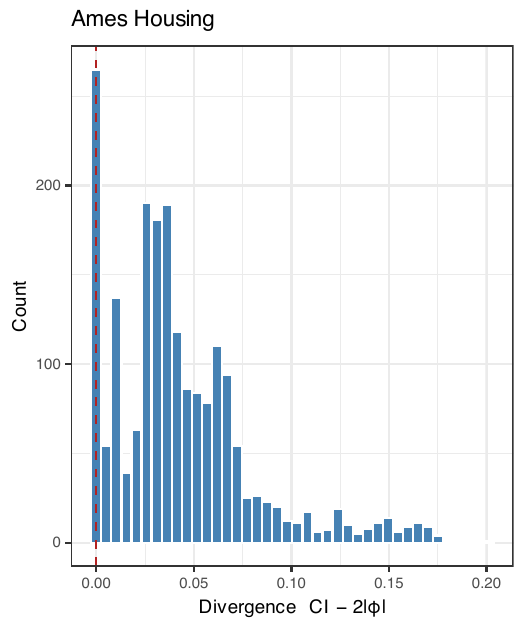}
    \caption{}
    \label{fig:ed-divergence-ames}
  \end{subfigure}
  \caption{\textbf{Distribution of the divergence
           $\delta = \mathrm{CI} - 2|\phi|$ between importance and
           influence.}
           \textbf{a},~German Credit; \textbf{b},~Ames Housing, for the
           concept--instance pairs of Figs.~\ref{fig:german-ci-vs-influence} and~\ref{fig:ames-ci-vs-influence}.
           $\delta = 0$ when CU is 0 or 1 and $\delta = \mathrm{CI}$ when
           CU $= 0.5$. Positive values quantify importance that is not
           visible as influence. Overall, 28\% of German Credit pairs
           and 8\% of Ames pairs have $\delta > 0.1$. Because
           $\delta = \mathrm{CI}\,(1 - |2\,\mathrm{CU} - 1|)$, this
           measures how often important concepts have intermediate
           utility.}
  \label{fig:ed-divergence}
\end{figure}

\begin{figure}[ht]
  \centering
  \begin{subfigure}[b]{0.48\textwidth}
    \includegraphics[width=\linewidth]{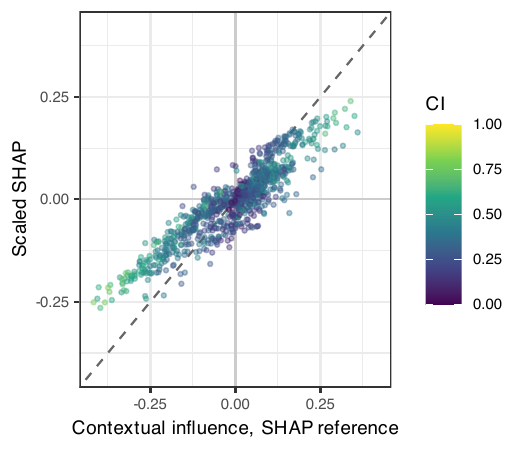}
    \caption{}
    \label{fig:ed-phiref-vs-shap-german}
  \end{subfigure}\hfill
  \begin{subfigure}[b]{0.48\textwidth}
    \includegraphics[width=\linewidth]{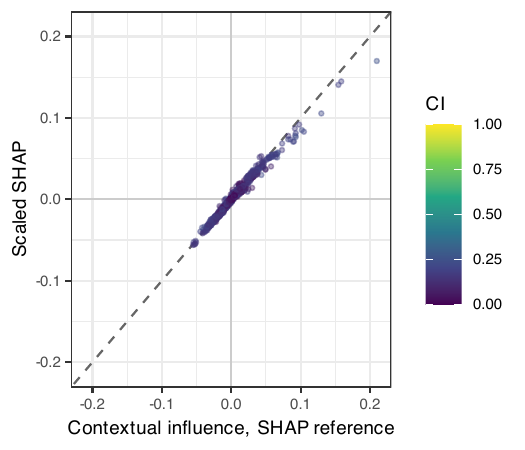}
    \caption{}
    \label{fig:ed-phiref-vs-shap-ames}
  \end{subfigure}
  \caption{\textbf{Contextual influence with SHAP's own reference versus
           scaled SHAP values.}
           \textbf{a},~German Credit; \textbf{b},~Ames Housing, for the
           concept--instance pairs of Figs.~\ref{fig:german-phi-vs-shap}
           and~\ref{fig:ames-phi-vs-shap}, coloured by CI. The dashed
           line is the diagonal. Contextual influence is here the mean
           change in output when the concept's values are replaced by
           those of each background instance while all other features
           keep their values
           (Proposition~\ref{prop:afa-special-case}a). Compared with
           $u^{\mathrm{ctr}} = 0.5$, the correlation with SHAP rises from
           $r = 0.82$ to $0.91$ for German Credit and from $0.69$ to
           $0.99$ for Ames. For the Ames model the two nearly coincide
           (slope 0.93), whereas for the German Credit model the slope
           is 0.61, which reflects interactions
           (Proposition~\ref{prop:afa-special-case}c).}
  \label{fig:ed-phi-vs-shap}
\end{figure}

\begin{figure}[ht]
  \centering
  \begin{subfigure}[b]{0.48\textwidth}
    \includegraphics[width=\linewidth]{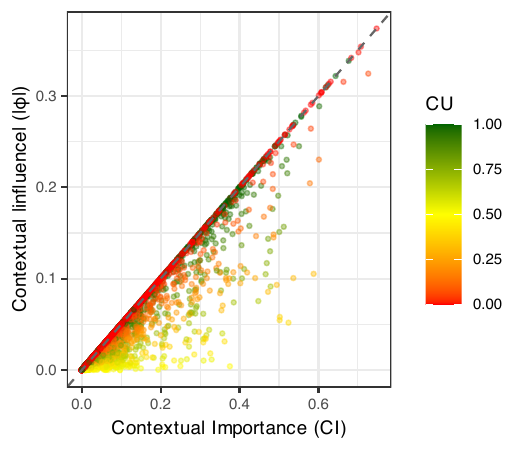}
    \caption{}
    \label{fig:ed-features-ciu}
  \end{subfigure}\hfill
  \begin{subfigure}[b]{0.48\textwidth}
    \includegraphics[width=\linewidth]{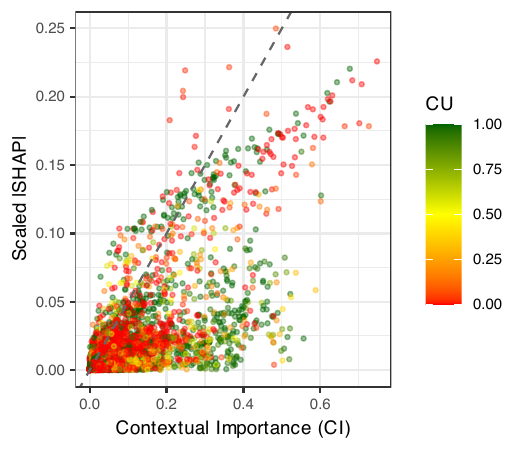}
    \caption{}
    \label{fig:ed-features-shap}
  \end{subfigure}
  \caption{\textbf{Importance versus influence for the single features of
           German Credit.}
           \textbf{a},~CI versus $|\phi|$ with $u^{\mathrm{ctr}} = 0.5$ and
           \textbf{b},~CI versus scaled Kernel SHAP values, for each of
           the 20 features in the 200 applicants of
           Fig.~\ref{fig:german}, coloured by CU. Among the
           feature--instance pairs with CI~$> 0.1$ (34\% of all pairs),
           the scaled SHAP value is below 0.02 in 41\% of cases, against
           4\% for $\phi$.}
  \label{fig:ed-features}
\end{figure}

\begin{figure}[h]
  \centering
  \begin{subfigure}[b]{0.48\textwidth}
    \includegraphics[width=\linewidth]{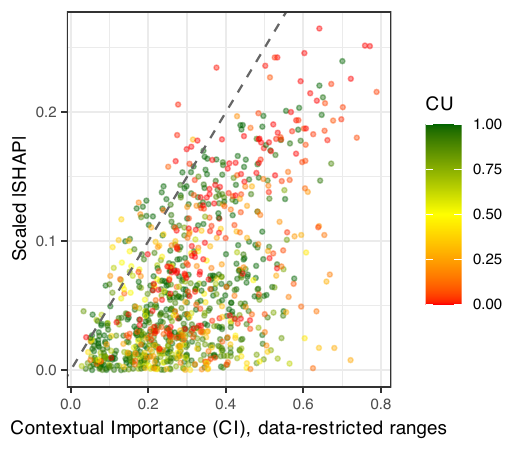}
    \caption{}
    \label{fig:ed-data-ranges-german}
  \end{subfigure}\hfill
  \begin{subfigure}[b]{0.48\textwidth}
    \includegraphics[width=\linewidth]{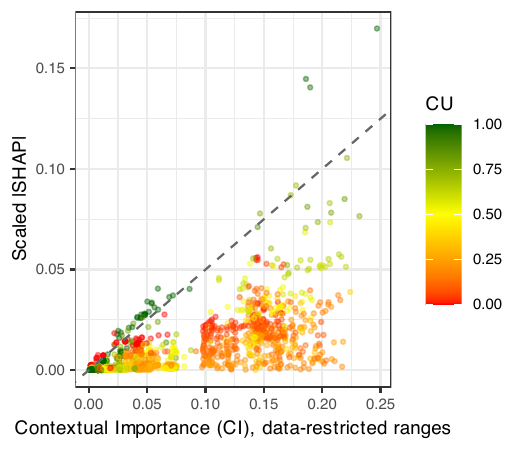}
    \caption{}
    \label{fig:ed-data-ranges-ames}
  \end{subfigure}
  \caption{\textbf{Robustness to the feature ranges.}
           CI computed from observed data only versus scaled SHAP values,
           for \textbf{a},~German Credit and \textbf{b},~Ames Housing,
           coloured by CU. Each concept takes its values jointly from
           100 observed instances, with all other features kept at their
           values in the explained instance (Methods), so no
           out-of-distribution combinations arise within a concept.
           CI from these ranges correlates with CI from the full ranges
           at $r = 0.97$ (German Credit) and $0.98$ (Ames), with medians
           7\% and 18\% lower. Among pairs with CI~$> 0.1$, the scaled SHAP
           value is below 0.02 in 23\% and 55\% of cases (full ranges:
           25\% and 56\%), against 5\% and 16\% for $\phi$.}
  \label{fig:ed-data-ranges}
\end{figure}

\end{document}